\documentclass[letterpaper, 10pt, conference]{ieeeconf}  %

\IEEEoverridecommandlockouts   %
\usepackage[noadjust]{cite}

\usepackage{amsmath,amssymb,amsfonts}
\usepackage{algorithm}
\usepackage{algorithmic}

\usepackage{graphicx}
\usepackage{textcomp}
\usepackage{xcolor}
\usepackage{booktabs}      %
\usepackage{siunitx}       %
\usepackage{float}         %
\usepackage{dblfloatfix}   %
\usepackage{cuted}         %
\usepackage{capt-of}       %
\usepackage[colorlinks=true,allcolors=blue]{hyperref}
\graphicspath{{figs/pdf/}}
\newcommand{\figdir}{figs/pdf/}

\newcommand{\placeholderfig}[3][\linewidth]{%
  \IfFileExists{\figdir#2}{\includegraphics[width=#1]{#2}}{%
    \fbox{\parbox[c][#3][c]{\dimexpr#1-2\fboxsep-2\fboxrule\relax}{\centering\small\texttt{PLACEHOLDER: \detokenize{#2}}}}}}

\newcommand{\tablenote}[1]{\par\vspace{0.35\baselineskip}\parbox{\linewidth}{\footnotesize #1}\par}

\providecommand{\sym}[1]{\texttt{#1}}
\newenvironment{symbolpar}{\par\begingroup\raggedright\setlength{\parindent}{1em}}{\par\endgroup}

\title{\LARGE \bf
SPECTRE: Skeleton Priority Estimation Conditioned on TAMP Refinement Evidence
}
\author{Jiacheng Xu, Yixuan Huang, Tom Silver\\
Princeton University}

\begin{document}

\maketitle
\thispagestyle{empty}
\pagestyle{empty}

\begin{strip}
  \vskip-24pt
  \centering   \placeholderfig[\textwidth]{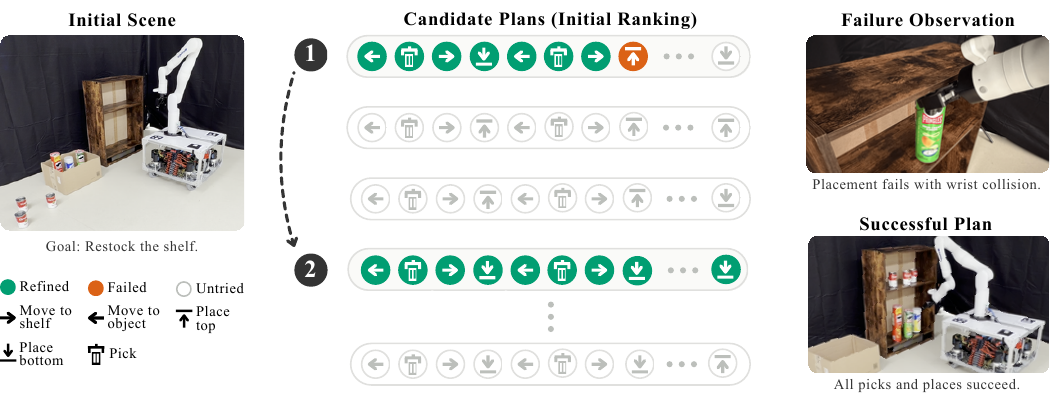}{5.5cm}
  \captionof{figure}{\textbf{SPECTRE uses refinement feedback to guide plan selection in a restocking task.} The robot must place tall and short cans on a shelf (left). Refinement of the initially highest-ranked plan fails because the arm lacks clearance to place a tall can on the top shelf (top right). SPECTRE uses this feedback to re-rank the remaining candidates (center) and selects a feasible plan that places tall cans on the bottom shelf (bottom right).}
  \label{fig:teaser}
\end{strip}

\begin{abstract}

Refining abstract plans into executable robot motions is a computational bottleneck in task and motion planning (TAMP). Learned plan rankers aim to reduce failed refinement attempts by predicting which plans will succeed. However, using only the initial scene or refinement success statistics leaves out information computed during failed attempts, such as which objects obstructed an action. We present SPECTRE, a learned plan ranker that uses this evidence to re-rank the remaining candidates after each failed refinement. The ranker learns how structured failure records and derived features should adjust its initial predictions from the scene and goal. We use the same record fields and derived features across all tested domains. We evaluate SPECTRE on three TAMP domains against a classical planner, two learned methods, and a vision-language model planner. SPECTRE reduces mean wall-clock time to the first feasible plan by 17--59\% relative to the fastest baseline in each domain. It also requires fewer failed refinement attempts on average than the learned baselines on harder problems excluded from training. Ablations show that using failure feedback reduces the mean number of failed refinement attempts by 57--60\% relative to the same ranker without feedback. Our results show that information computed during refinement is useful for learning to guide task and motion planning. Website: \url{https://spectre-tamp.github.io/}
\end{abstract}

\section{Introduction}\label{sec:intro}

Robot planning must find action sequences that reach a goal while satisfying physical constraints, such as avoiding collisions or fitting objects into a tight space. Task and motion planning (TAMP)~\cite{garrettIntegratedTaskMotion2021,garrettPDDLStreamIntegratingSymbolic2020a} addresses this through two interconnected processes: a symbolic layer proposes high-level plans (skeletons) and a continuous layer fills in the geometric details. One bottleneck in TAMP is selecting which abstract plan to refine. For example, candidate plans for restocking a shelf differ in where they place each object (Fig.~\ref{fig:teaser}). An object may fit on a shelf, but its initial position can require a grasp that leaves too little clearance for placement. A plan that assigns the object to that shelf can fail during refinement, requiring the planner to try another candidate. Refinement can dominate planning time~\cite{garrettIntegratedTaskMotion2021,wellsLearningFeasibilityTask2019}, and the cost of these failed attempts increases with plan length and object count.

A growing body of work uses machine learning to address this bottleneck by predicting geometric feasibility before refinement~\cite{wellsLearningFeasibilityTask2019, khodeirLearningSearchTask2023}. PIGINet~\cite{yangPIGINetSequenceBasedPlan2023} predicts whole-plan feasibility from the initial scene and goal. Adaptive methods such as LAZY~\cite{khodeirPolicyGuidedLazySearch2023} guide search using refinement success and attempt statistics. These statistics summarize outcomes but omit geometric details of the attempts, such as which objects obstructed an action. Classical TAMP methods use this information through mechanisms such as backtracking and constraint updates (Sec.~\ref{sec:rw-failure}).

We propose to rank plans using evidence computed during refinement. Our method, \textbf{SPECTRE}---\textbf{S}keleton \textbf{P}riority \textbf{E}stimation \textbf{C}onditioned on \textbf{T}AMP \textbf{R}efinement \textbf{E}vidence---learns how this evidence should change the ranking of the remaining candidates. Before refinement, SPECTRE orders candidate plans based on scene geometry and the goal. After a failed attempt, SPECTRE uses the accumulated failure reports to re-rank the remaining candidates. This allows SPECTRE to promote plans that address an observed obstruction and demote plans that repeat failed actions without changing the relevant conditions. Fig.~\ref{fig:teaser} illustrates this behavior in a restocking task. The ranker can also use learned relationships between failure evidence and plan feasibility to adjust the priorities of less directly related candidates. We make the following contributions:

\textbf{Problem formulation.} We formalize adaptive skeleton selection as choosing which plan to refine next using the problem specification and accumulated refinement failures.

\textbf{Approach.} We develop SPECTRE, a learned plan ranker that combines structured records of failed actions and object interactions with derived features. These records reuse information already computed by the refiner, without additional geometric queries. We use the same architecture and failure-record representation across environments.

\textbf{Empirical study.} We evaluate SPECTRE on StickButton2D~\cite{huangKinDERPhysicalReasoning2026} and two new domains against a classical planner, two learned baselines, and a vision-language model (VLM) planner. SPECTRE reduces mean wall-clock time to the first feasible plan by 17--59\% relative to the fastest baseline in each domain. On harder problems excluded from training, it requires fewer failed refinement attempts on average than the learned baselines. Ablations show that refinement feedback reduces failed refinement attempts relative to static ranking.

\textbf{Real-world validation.} We demonstrate SPECTRE in a real-to-sim-to-real restocking task (Sec.~\ref{sec:real-world}).

Our results show that learning to use refinement feedback can reduce the computational cost of finding a feasible plan.

\section{Related Work}\label{sec:related}

\subsection{Learned Feasibility Prediction}\label{sec:rw-learned}

A growing body of work learns to predict geometric feasibility to reduce unsuccessful refinement attempts. Some prior approaches place the learned guidance within the search, such as by learning heuristics from expert demonstrations~\cite{chitnisGuidedSearchTask2016a}, using a graph neural network to guide best-first search~\cite{khodeirLearningSearchTask2023}, or training a support vector machine or convolutional neural network to predict motion-planning feasibility~\cite{wellsLearningFeasibilityTask2019, xuAcceleratingIntegratedTask2022}. Geometric Reasoning Networks~\cite{bouhsain2024learning} predict action and grasp feasibility and identify potential kinematic limitations and grasp obstructions. Driess et al.~\cite{driess2020deep} use a neural network to predict goal-achieving action sequences. PIGINet~\cite{yangPIGINetSequenceBasedPlan2023} uses a transformer-based model to predict whole-plan feasibility from the initial scene and goal state prior to invoking motion planners. SPECTRE additionally conditions plan rankings on feedback from failed refinements of the current problem. We compare against PIGINet in our experiments.
\subsection{Failure Evidence in TAMP}\label{sec:rw-failure}

Classical TAMP methods use refinement failures to guide subsequent planning. Culprit detection computes minimal explanations of refinement failures to direct backtracking~\cite{lagriffoulCombiningTaskMotion2016}. Geometric backtracking searches over continuous parameters and prunes geometrically inconsistent choices~\cite{bidotGeometricBacktrackingCombined2017}. Incremental constraint-based planning adds motion-level infeasibility constraints to the task-level satisfiability modulo theories (SMT) encoding~\cite{t.dantamIncrementalTaskMotion2016}. Srivastava et al.~\cite{srivastava2014combined} use an interface layer to translate geometric causes of a failed refinement into symbolic per-environment predicates to guide the task planner. Navigation among movable obstacles (NAMO) solvers can move obstacles to reconnect free space~\cite{stilman2004navigation}.

Learning-based methods also use refinement feedback. Sung et al.~\cite{sung2022learning} learn supervised culprit-action prediction to choose backjumping targets within a single search tree. The eTAMP method uses bandits to inform skeleton selection from a top-k planner~\cite{renExtendedTreeSearch2021}. Counterexample-guided abstraction repair~\cite{thomasonCounterexampleGuidedRepairSymbolicGeometric2021} edits the symbolic preconditions and effects of controllers from observed execution failures, improving the abstraction over time, but it still requires domain-specific models and pre-specified predicate templates. LAZY~\cite{khodeirPolicyGuidedLazySearch2023} tracks success and attempt statistics of individual streams to guide search online within a planning episode. Our approach learns to re-rank candidate plans from structured failure records. We use the same architecture and failure-record representation across environments. We compare against a classical TAMP planner and LAZY in our experiments.

\subsection{Failure Feedback in LLM/VLM Planners}\label{sec:rw-fm}

Large language models (LLMs) and VLMs can use failure feedback to guide planning. LLM$^3$~\cite{wangLLM3LargeLanguage2024} uses a single LLM to propose symbolic action sequences and their continuous parameters. It adds descriptions of motion failures to the prompt and replans. CoPAL~\cite{joublinCoPALCorrectivePlanning2024} uses a hierarchy of LLM agents for planning. It passes text descriptions of execution failures to the high-level planner for replanning. AHA~\cite{duanAHAVisionLanguageModelDetecting2024} is a VLM fine-tuned to detect and explain manipulation failures in natural language. These explanations can support downstream planners and reward shaping. SPECTRE ranks plans whose symbolic validity is established by an abstract planner. We train the ranker on refinement outcomes to prioritize candidates that can be refined successfully. It uses structured failure records and a small local network to update plan rankings. These updates avoid repeated language-model calls, which can dominate planning time (Sec.~\ref{sec:experiments}). We evaluate this approach against KinDER's VLMPlan~\cite{huangKinDERPhysicalReasoning2026}, measuring failed refinement attempts and total planning time.

\begin{figure*}[!t]
  \centering
  \placeholderfig[\textwidth]{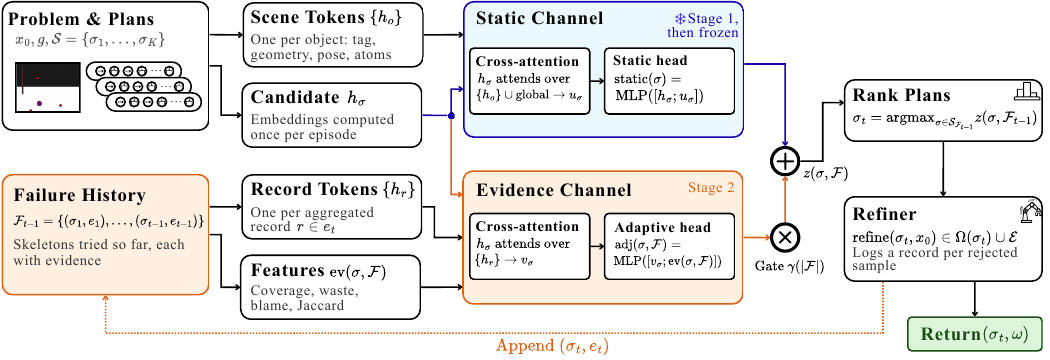}{7cm}
  \caption{SPECTRE architecture. A candidate's score sums a static channel that accounts for the plan, scene, and goal (trained on Stage 1, then frozen) and a failure-based evidence channel that reads the record tokens and compiled scalars (Stage 2). After each failed refinement, the new evidence is appended, and the remaining pool is re-scored.}
  \label{fig:architecture}
\end{figure*}

\section{Background and Problem Formulation}\label{sec:problem}

We provide a brief overview of TAMP here and refer to~\cite{fikesStripsNewApproach1971, garrettIntegratedTaskMotion2021, garrettPDDLStreamIntegratingSymbolic2020a, guoRecentTrendsTask2023, karamanSamplingbasedAlgorithmsOptimal2011, zhaoSurveyOptimizationBasedTask2025} for more details. We work in the fully observable, deterministic setting with continuous states and actions, as is common in TAMP, and follow the bilevel TAMP framework~\cite{garrettIntegratedTaskMotion2021, mendez-mendezEmbodiedLifelongLearning2023}, which decomposes planning into two layers: obtain plan skeletons at the discrete level using standard planning, then refine the low-level details.

Let $\mathcal{O}$ be a finite set of typed objects. A concrete state $x$ describes the robot configuration and the shapes and poses of the objects. The domain provides an abstraction function $\mathrm{abs}$ that maps each concrete state to an abstract state $s = \mathrm{abs}(x)$, the set of ground atoms over $\mathcal{O}$ that are true in $x$ (e.g., \texttt{OnShelf(block)}). Atoms not present in $s$ are false.
A TAMP problem consists of an initial concrete state $x_0$ and a goal $g$, a set of ground atoms. A concrete state $x$ satisfies the goal when $g \subseteq \mathrm{abs}(x)$.

A candidate plan skeleton of length $L$ is given by $\sigma = (s_0, a_1, s_1, \dots, a_L, s_L)$. Each $a_j$ is an operator with its discrete arguments bound and its continuous parameters unbound. The operators are applicable in sequence, and their symbolic effects induce the states $s_1, \dots, s_L$~\cite{fikesStripsNewApproach1971}. We require $s_0 = \mathrm{abs}(x_0)$ and $g \subseteq s_L$.
We write $\mathrm{args}(a_j) \subseteq \mathcal{O}$ for the objects bound to the discrete arguments of $a_j$.
Each operator $a_j$ has a continuous parameter domain $\Omega_j$. A full assignment $\omega = (\omega_1, \dots, \omega_L) \in \Omega(\sigma) = \Omega_1 \times \dots \times \Omega_L$ specifies values for all continuous parameters, such as grasps or placement poses. A low-level controller executes each fully bound operator and produces a motion trajectory. Executing the $L$ controllers in order from $x_0$ yields states $x_1, \dots, x_L$.

The assignment $\omega$ is consistent when $\mathrm{abs}(x_j) = s_j$ for all $j = 1, \dots, L$ and each controller's trajectory satisfies the domain's geometric constraints (e.g., collision-freeness). \emph{Refinement} searches for a consistent assignment of continuous parameters for the low-level controllers.
We define a possibly stochastic refiner interface $\mathrm{refine}(\sigma, x_0) \in \Omega(\sigma) \cup \{\bot\}$. The refiner returns a consistent assignment $\omega$ if one is found within its budget, and $\bot$ otherwise. A failed attempt does not prove that the skeleton is infeasible. Section~\ref{sec:records} extends this interface to return structured failure records.
The abstraction omits geometric details needed to determine whether a skeleton has a consistent refinement. Planners must therefore choose which candidates to refine. Failed attempts consume computation and can guide later choices.

\textbf{Problem statement.} Given a TAMP problem $(x_0, g)$ and a computation budget, find a solution $(\sigma, \omega)$ consisting of a goal-reaching skeleton and a consistent refinement. A planning episode is a run of the planner on this problem. It ends when a solution is found, the planner terminates without one, or the budget is exhausted.

Let $Y = 1$ if the episode returns a solution and $Y = 0$ otherwise. Let $N_{\mathrm{fail}}$ be the number of unsuccessful refinement attempts and $\tau_{\mathrm{total}}$ the episode's total wall-clock time. We aim to minimize $\mathbb{E}[1 - Y]$, $\mathbb{E}[N_{\mathrm{fail}}]$, and $\mathbb{E}[\tau_{\mathrm{total}}]$. Expectations are over problems and planner stochasticity and include both successful and failed episodes. Total runtime includes all planning and inference, including work that produces no candidate for refinement.

\section{SPECTRE}\label{sec:method}

We first describe how SPECTRE selects skeletons from a candidate pool using refinement feedback (Sec.~\ref{sec:overview}). We then define the failure records returned by the refiner (Sec.~\ref{sec:records}) and the features that relate these records to untried candidates (Sec.~\ref{sec:features}). The ranker combines these inputs with the scene and goal to score candidates (Sec.~\ref{sec:architecture}). We first train the ranker without feedback, then learn to adjust its scores from failure evidence (Sec.~\ref{sec:training}).

\subsection{Feedback-Guided Skeleton Selection}\label{sec:overview}

For each problem $(x_0, g)$, we use top-$k$ planning~\cite{katzNovelIterativeApproach2018} to generate a fixed \emph{pool} $\mathcal{S} = \{\sigma_1, \dots, \sigma_K\}$ of $K$ goal-reaching skeletons. SPECTRE initially scores these candidates from the scene and goal, with an empty failure history $\mathcal{F}_0 = \emptyset$. It passes the highest-scoring skeleton to the refiner. On success, the planner returns the solution.

After a failed attempt $t$, the refiner returns failure records $e_t \in \mathcal{E}$ (Sec.~\ref{sec:records}). SPECTRE stores the attempted skeleton $\hat{\sigma}_t$ with these records in the history
\begin{equation}
\mathcal{F}_t = \{ (\hat{\sigma}_1, e_1), \dots, (\hat{\sigma}_t, e_t) \}.
\label{eq:failure-history}
\end{equation}

Given a failure history $\mathcal{F}$, the untried candidates are
\begin{equation}
\mathcal{S}_{\mathcal{F}} = \mathcal{S} \setminus \{\, \hat{\sigma} : (\hat{\sigma}, e) \in \mathcal{F} \,\}.
\label{eq:untried-pool}
\end{equation}
SPECTRE re-scores these candidates using $(x_0, g, \mathcal{S}, \mathcal{F})$ and refines the highest-scoring one. It repeats this process until it finds a solution, exhausts the pool, or reaches the computation budget.

For this fixed-pool procedure, an episode with $T \leq K$ refinement attempts has $N_{\mathrm{fail}} = T - Y$ failed attempts. Its total wall-clock time is
\begin{equation}
\tau_{\mathrm{total}} = \tau_{\mathrm{plan}} + \tau_{\mathrm{inf}} + \tau_{\mathrm{ref}},
\label{eq:wallclock}
\end{equation}
where $\tau_{\mathrm{plan}}$ is the pool-generation time, $\tau_{\mathrm{inf}}$ is the total time spent scoring and selecting candidates, and $\tau_{\mathrm{ref}}$ is the total refinement time. We include all work performed before termination, including interrupted computations.

An exhausted pool could be replenished if computation budget remains. This extension would retain the failure history and add pool-generation time to the runtime.

\subsection{Failure Records}\label{sec:records}

We extend the refiner to return structured failure records when an attempt fails:
\begin{equation}
\mathrm{refine}(\sigma, x_0) \in \Omega(\sigma) \cup \mathcal{E}.
\label{eq:refinement-feedback}
\end{equation}
On failure, the refiner returns a set of structured records $e \in \mathcal{E}$ in place of $\bot$.

Refinement samples continuous parameters $\omega_j \in \Omega_j$ for the operators $a_1, \dots, a_L$, checking each sample against the consistency conditions of Sec.~\ref{sec:problem}. A sample is \emph{rejected} when either condition fails: the controller's trajectory violates a geometric constraint (a \emph{constraint rejection}), or executing it yields a state $x_j$ with $\mathrm{abs}(x_j) \neq s_j$ (an \emph{effect mismatch}, as when a press attempted from out of reach changes nothing). The refiner emits one record $r$ per rejected sample. The record contains the step that failed (its ground operator, i.e., operator schema and arguments, which we write $\mathrm{op}(r)$, and its index $j$ in the skeleton, also kept as the fraction $j/L$), the number of samples drawn for that step so far, and the abstract state change, represented by the atoms added or deleted between $s_j$ and $s_0$. When the failed check is a geometric constraint, it names the objects involved (for a collision, the objects in contact); these are the record's \emph{culprits}, $\mathrm{culprits}(r) \subseteq \mathcal{O}$. An effect mismatch names no culprits, so $\mathrm{culprits}(r) = \emptyset$. The evidence $e$ returned on failure is the finite set of these records; $\mathcal{E}$ is the set of all such record sets, and we write $\mathrm{culprits}(e) = \bigcup_{r \in e} \mathrm{culprits}(r)$ for the culprits of a whole failure.

\textbf{Implementation details.} These records contain values already computed during refinement, so collecting them requires logging but no additional geometric queries. We keep all fields and leave it to the ranker (Sec.~\ref{sec:architecture}) and the compiled features (Sec.~\ref{sec:features}) to determine which are relevant.
Because refinement is sampling-based, one failed candidate can produce many near-identical records, one per rejected sample. We aggregate them to one record per ground operator $\mathrm{op}(r)$, keeping the deepest step reached, the summed effort, and the union of culprits. Without this, a step retried across hundreds of sampled parameters would contribute hundreds of records differing only in the sampled values, which the record does not store.

\subsection{Compiled Evidence Features}
\label{sec:features}

Four scalar features are computed for each untried candidate $\sigma \in \mathcal{S}_{\mathcal{F}}$ from the failure history $\mathcal{F}$; each is a function of the pair $(\sigma, \mathcal{F})$. These features summarize how each candidate relates to the refinement failures observed so far. The raw records are learnable directly, but a small amount of feature engineering improves the learning signal (Sec.~\ref{sec:ablation}).

\textbf{Coverage.} Let the \emph{manipulated set} of a candidate be
\begin{equation}
  M(\sigma) = \bigcup_{j=1}^{L} \mathrm{args}(a_j),
\end{equation}
the objects that candidate skeleton $\sigma$ operates on, where $L$ is the length of $\sigma$. Let the \emph{culprit pool} be
\begin{equation}
  C(\mathcal{F}) = \bigcup_{(\hat\sigma, e) \in \mathcal{F}} \mathrm{culprits}(e),
  \label{eq:culprit-pool}
\end{equation}
the objects named in collision checks so far in this problem. Coverage is the fraction of these objects that the candidate manipulates,
\begin{equation}
  \mathrm{coverage}(\sigma, \mathcal{F}) = \frac{|M(\sigma) \cap C(\mathcal{F})|}{|C(\mathcal{F})|},
\end{equation}
i.e., recall over culprit objects, set to $0$ when $C(\mathcal{F}) = \emptyset$.

\textbf{Waste.} Waste is the fraction of the candidate's manipulated objects that have never been seen in collision checks,
\begin{equation}
  \mathrm{waste}(\sigma, \mathcal{F}) = \frac{|M(\sigma) \setminus C(\mathcal{F})|}{|M(\sigma)|},
\end{equation}
i.e., one minus precision, defined as $0$ when $M(\sigma) = \emptyset$.

\textbf{Blame.} Blame accumulates over the operators the candidate would run,
\begin{equation}
  \mathrm{blame}(\sigma, \mathcal{F}) = \sum_{j=1}^{L} \log\big(1 + \mathrm{att}(a_j, \mathcal{F})\big),
\end{equation}
where
\begin{equation}
  \mathrm{att}(a, \mathcal{F}) = \big|\{\, (\hat\sigma, e) \in \mathcal{F} : \mathrm{op}(r) = a \text{ for some } r \in e \,\}\big|
\end{equation}
is the number of failed candidates in $\mathcal{F}$ with a record at the ground operator $a$. A candidate's blame rises with the number of its steps that have previously failed and with how often each has failed. Coverage and waste capture relational culprit statistics; blame captures per-operator failure counts.

\textbf{Jaccard.} The last feature is the set overlap between the candidate's manipulated objects and those of the candidates that have already failed,
\begin{equation}
  \mathrm{jaccard}(\sigma, \mathcal{F}) = \frac{|M(\sigma) \cap U(\mathcal{F})|}{|M(\sigma) \cup U(\mathcal{F})|},
  \qquad U(\mathcal{F}) = \bigcup_{(\hat\sigma, e) \in \mathcal{F}} M(\hat\sigma),
\end{equation}
defined as $0$ when $M(\sigma) \cup U(\mathcal{F}) = \emptyset$.

\begin{figure*}[!t]
\centering
\placeholderfig[\textwidth]{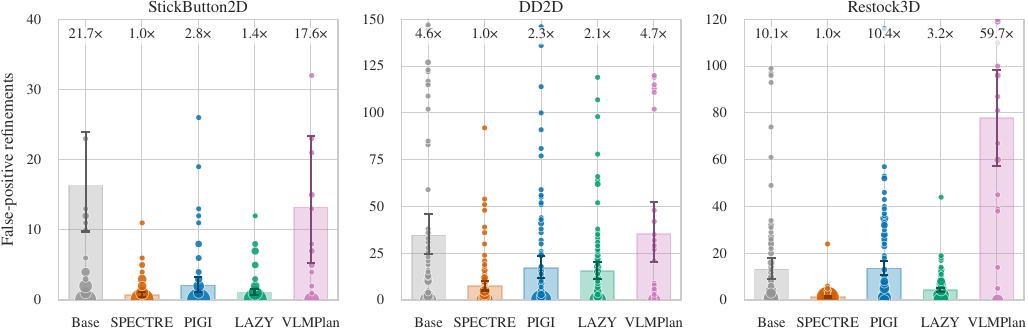}{4.2cm}\\[3pt]
\placeholderfig[\textwidth]{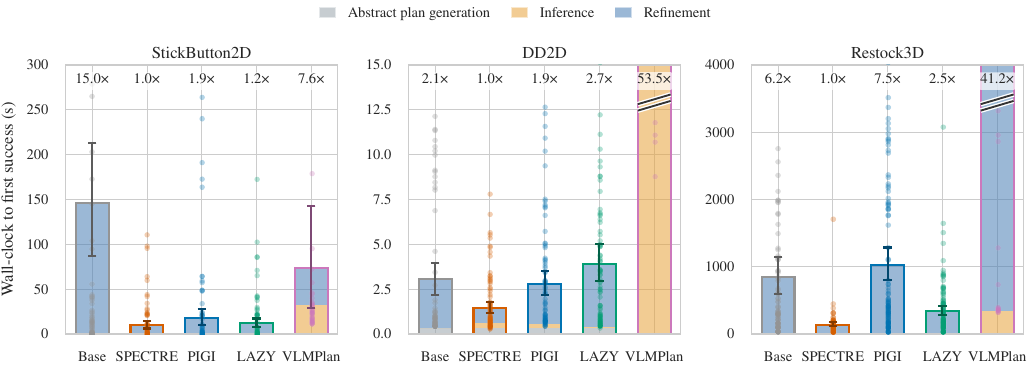}{4.2cm}
\caption{Failed refinements before first success (top) and wall-clock time to first success (bottom), per environment, for Base, SPECTRE, PIGINet, LAZY, and VLMPlan. Strip plots show per-problem values, overlaid with bars showing the mean and 95\% bootstrap CI; the $y$-axis is truncated at the 95th percentile of the non-VLMPlan points, which hold the largest outliers, for clarity of scale. Wall-clock bars are broken down into abstract plan generation, inference, and refinement time. The ratio above each bar is that method's mean divided by SPECTRE's mean in the same panel.}
\label{fig:main-results}
\end{figure*}

\subsection{Ranker Architecture}\label{sec:architecture}

For each candidate, the ranker combines a static score based on the scene and goal with an adjustment based on the failure history (Figure~\ref{fig:architecture}).

\textbf{Encoders.} We encode each object $o \in \mathcal{O}$ as a token $h_o$ containing its tag, geometry as a point set (a boundary ring in 2D or a point cloud in 3D), pose, and object-centric initial and goal atoms. Set-attention layers let these tokens attend to each other~\cite{leeSetTransformerFramework2019, zaheer2017deep}. For each candidate skeleton $\sigma$, we form step embeddings from operator and positional embeddings grounded in the same scene objects. Multihead attention pooling (MAP) combines the step embeddings into a candidate embedding $h_\sigma$. We encode each aggregated failure record $r$ as a token $h_r$ (Sec.~\ref{sec:records}).

\textbf{Scorer.} Each candidate's score combines a static score with an evidence adjustment scaled by a gate:
\begin{equation}
z(\sigma, \mathcal{F}) = \mathrm{static}(\sigma) + \gamma(|\mathcal{F}|) \cdot \mathrm{adj}(\sigma, \mathcal{F}).
\label{eq:scorer}
\end{equation}

For the static score, the candidate embedding $h_\sigma$ cross-attends the scene tokens and one global token to produce a candidate-specific scene representation $u_\sigma$. The global token encodes the object count, pool size, mean skeleton length, and atoms with no object arguments, such as \texttt{HandEmpty()}. A multilayer perceptron (MLP) computes the static score as $\mathrm{MLP}([h_\sigma; u_\sigma])$. We freeze this channel after training stage~1 (Sec.~\ref{sec:training}).

For the evidence adjustment, $h_\sigma$ cross-attends the failure-record tokens through a separate attention channel to produce $v_\sigma$. A separate MLP computes the adjustment as $\mathrm{MLP}([v_\sigma; \mathrm{ev}(\sigma, \mathcal{F})])$, where $\mathrm{ev}(\sigma, \mathcal{F})$ is the vector of compiled features from Sec.~\ref{sec:features}. The gate $\gamma$ depends on the number of failed attempts $|\mathcal{F}|$. With no failures, $\mathrm{adj}(\sigma, \emptyset) = 0$, so the initial ranking uses only the static score.

\subsection{Training}\label{sec:training}

We sample training problems $(x_0, g)$ from a distribution $\mathcal{D}$. For each problem, we generate a candidate pool and refine its skeletons to collect refinement outcomes and failure records. We evaluate on held-out problems from $\mathcal{D}$ and on harder problems from shifted distributions $\mathcal{D}'$ (Sec.~\ref{sec:experiments}).

\textbf{Failure-context sampling.} Each training example pairs a problem with a sampled failure history $\mathcal{F}$. We sample from that problem's unsuccessful refinement attempts and retain the attempted skeletons and their failure records.

\textbf{Two-stage training.} In stage~1, we train the static channel without failure evidence. Here $\mathcal{F} = \emptyset$, so $z(\sigma, \emptyset) = \mathrm{static}(\sigma)$ and $\mathcal{S}_{\emptyset} = \mathcal{S}$. In stage~2, we freeze the static channel and train the evidence channel, including its record encoder, attention layers, adjustment MLP, and gate.

\textbf{Loss.} We use a listwise top-1 Plackett-Luce loss~\cite{plackettAnalysisPermutations1975, caoLearningRankPairwise2007, xia2008listwise}. Let $P \subseteq \mathcal{S}$ be the candidates with successful refinements. For a sampled failure history $\mathcal{F}$, we normalize the scores of the untried candidates $\mathcal{S}_{\mathcal{F}}$ with a softmax. The loss is the negative logarithm of the total probability assigned to successfully refined candidates:
\begin{equation}
\mathcal{L}_{\mathrm{PL}}(\mathcal{F}) = -\log \frac{\sum_{\sigma \in P \cap \mathcal{S}_{\mathcal{F}}} \exp z(\sigma, \mathcal{F})}{\sum_{\sigma \in \mathcal{S}_{\mathcal{F}}} \exp z(\sigma, \mathcal{F})}.
\label{eq:pl-loss}
\end{equation}

This loss encourages the ranker to prioritize candidates with successful refinements.

\section{Experiments}\label{sec:experiments}

Our experiments address the following questions:
\begin{enumerate}
    \item How does SPECTRE compare with existing planners in failed refinement attempts and total planning time?
    \item How well does SPECTRE generalize to harder problems excluded from training?
    \item How do failure records and compiled features affect performance relative to static ranking?
    \item Can SPECTRE guide planning for a real robot?
\end{enumerate}

\subsection{Environments}\label{sec:envs}

We evaluate the planners in three manipulation environments with different sources of refinement failure.

\textbf{StickButton2D (SB2D).} A robot must press buttons in two regions, using a stick to reach one region~\cite{huangKinDERPhysicalReasoning2026}. Refinement can fail because a press is out of reach or would trigger an unintended button. Problems contain 1, 2, 3, or 5 buttons.

\textbf{Drawer Decluttering 2D (DD2D).} The robot must retrieve a target from a cluttered drawer, staging blocking objects on a small tray when needed. Refinement can fail if blockers remain in the target's grasp corridor or cannot be placed on the tray. Problems require staging 0 to 3 blockers.

\textbf{Restock3D.} The robot must pack objects of varying widths and heights onto two shelf levels with different clearances. Refinement can fail if an object or its required grasp lacks clearance, or if too many objects are assigned to one level. Problems contain 6 to 9 objects.
\subsection{Setup and Baselines}\label{sec:setup}

We compare SPECTRE with four baselines that differ in how they use scene information and refinement feedback.

\textbf{Data collection.} For each environment, we generate 300--400 random training problems and 100--120 held-out test problems, stratified by difficulty. SPECTRE, PIGINet, and LAZY share the training problems. We generate a pool of $K \leq 200$ skeletons for each problem. Pool sizes vary with environment and difficulty to improve the chance of including a refinable skeleton. We refine every skeleton to record its outcome and wall-clock time.

\textbf{Baselines.} \emph{Pure planning} (Base in figures and tables) generates abstract plans using heuristic search. We use the same planner for candidate-pool generation. Our reimplementation of \emph{PIGINet}~\cite{yangPIGINetSequenceBasedPlan2023} (PIGI in tables) receives privileged object geometry alongside its image features. For \emph{LAZY}~\cite{khodeirPolicyGuidedLazySearch2023}, we adapt the authors' code, which guides search using per-operator feasibility statistics accumulated within an episode. \emph{VLMPlan}~\cite{huangKinDERPhysicalReasoning2026} is the KinDER VLM planner, using GPT-5.6 terra with repeated prompting to propose candidate plans. We also evaluate ablations of SPECTRE (Sec.~\ref{sec:ablation}).

\begin{table}[!t]
\centering
\caption{Generalization to unseen difficulty}
\label{tab:generalization-fp}
\footnotesize
\setlength{\tabcolsep}{3pt}
\begin{tabular}{l S[table-format=3.2] S[table-format=3.2] S[table-format=+2.2] @{\,/\,} S[table-format=+2.2] @{\%\,/\,} l}
\toprule
& {Full} & {$-$Hard} & \multicolumn{3}{c}{{$\Delta$ (abs.\,/\,\%\,/\,CI)}} \\
\midrule
\multicolumn{6}{l}{\textit{StickButton2D} (hardest stratum $b_5$)} \\
\quad Base    & 61.56  & {--}  & \multicolumn{3}{c}{--} \\
\quad SPECTRE & 1.72   & 2.12  & +0.40  & +23.26 & $[-0.16, +1.08]$ \\
\quad PIGI    & 6.72   & 4.92  & -1.80  & -26.79 & $[-4.92, +1.12]$ \\
\quad LAZY    & 2.56   & 2.36  & -0.20  & -7.81  & $[-0.64, +0.16]$ \\
\quad VLMPlan & 44.50  & {--}  & \multicolumn{3}{c}{--} \\
\midrule
\multicolumn{6}{l}{\textit{DD2D} (hardest stratum $s_3$)} \\
\quad Base    & 118.76 & {--}  & \multicolumn{3}{c}{--} \\
\quad SPECTRE & 12.44  & 19.12 & +6.68  & +53.70 & $[-1.04, +14.68]$ \\
\quad PIGI    & 46.00  & 78.56 & +32.56 & +70.78 & $[+19.52, +45.88]$ \\
\quad LAZY    & 36.00  & 39.08 & +3.08  & +8.56  & $[+0.60, +5.56]$ \\
\quad VLMPlan & 59.30  & {--}  & \multicolumn{3}{c}{--} \\
\midrule
\multicolumn{6}{l}{\textit{Restock3D} (hardest stratum $n_9$)} \\
\quad Base    & 25.05  & {--}  & \multicolumn{3}{c}{--} \\
\quad SPECTRE & 1.10   & 1.50  & +0.40  & +36.36 & $[-0.15, +0.95]$ \\
\quad PIGI    & 38.15  & 62.92 & +24.77 & +64.94 & $[+8.95, +37.97]$ \\
\quad LAZY    & 5.65   & 7.60  & +1.95  & +34.51 & $[+0.55, +3.70]$ \\
\quad VLMPlan & 127.80 & {--}  & \multicolumn{3}{c}{--} \\
\bottomrule
\end{tabular}
\tablenote{FP refinements on each environment's hardest stratum for models trained on all strata (Full) versus with the hardest stratum held out ($-$Hard). $\Delta$ is the paired per-problem difference ($-$Hard minus Full), reported as absolute difference, percent change relative to Full, and a 95\% bootstrap CI on the absolute difference; positive means degradation.}
\end{table}
\begin{table}[!t]
\centering
\caption{Ablation of refinement feedback}
\label{tab:ablation-additive-fp}
\footnotesize
\setlength{\tabcolsep}{4pt}
\begin{tabular}{l S[table-format=3.2] S[table-format=+2.2] @{\,/\,} S[table-format=+2.2] @{\%\,/\,} l}
\toprule
& {FP} & \multicolumn{3}{c}{{$\Delta$ vs.\ static (abs.\,/\,\%\,/\,CI)}} \\
\midrule
\multicolumn{5}{l}{\textit{StickButton2D}} \\
\quad SPECTRE-static   & 1.86  & \multicolumn{3}{c}{--} \\
\quad $+$ Records      & 1.76  & -0.10 & -5.38  & $[-0.36, +0.12]$ \\
\quad $+$ Features     & 0.75  & -1.11 & -59.68 & $[-2.21, -0.39]$ \\
\midrule
\multicolumn{5}{l}{\textit{DD2D}} \\
\quad SPECTRE-static   & 17.31 & \multicolumn{3}{c}{--} \\
\quad $+$ Records      & 15.76 & -1.55 & -8.95  & $[-3.83, +0.40]$ \\
\quad $+$ Features     & 7.46  & -9.85 & -56.90 & $[-13.84, -6.24]$ \\
\midrule
\multicolumn{5}{l}{\textit{Restock3D}} \\
\quad SPECTRE-static   & 3.09  & \multicolumn{3}{c}{--} \\
\quad $+$ Records      & 2.77  & -0.33 & -10.51 & $[-0.73, -0.02]$ \\
\quad $+$ Features     & 1.30  & -1.79 & -57.95 & $[-2.63, -1.10]$ \\
\bottomrule
\end{tabular}
\tablenote{FP refinements for SPECTRE-static, then adding the failure-record channel ($+$Records) and the compiled scalar features ($+$Features). $\Delta$ is the paired per-problem difference vs.\ SPECTRE-static, reported as absolute difference, percent change relative to SPECTRE-static, and a 95\% bootstrap CI on the absolute difference; negative means fewer failed attempts (better).}
\end{table}

\subsection{Metrics}\label{sec:metrics}

We report failed refinement attempts before the first success (FP in figures and tables) and wall-clock time to that success. We report means with 95\% bootstrap confidence intervals (CIs). Runtime is broken down into abstract plan generation, inference, and refinement (Eq.~\ref{eq:wallclock}). Refinement attempts vary in cost because they can fail at different steps and require different amounts of sampling.

\begin{figure*}[!t]
\centering
\placeholderfig[\textwidth]{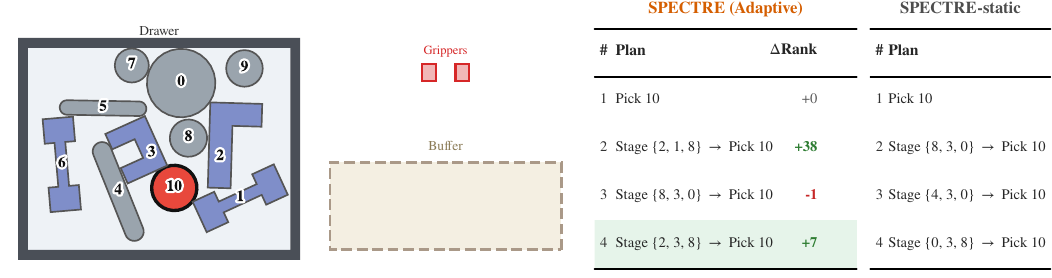}{5.5cm}
\caption{SPECTRE (Adaptive) vs SPECTRE-static example on DD2D, with a top-down view. The grippers must pick up the red target and can stage clutter into the buffer to clear the grasp corridor  (left). We show a comparison between SPECTRE vs SPECTRE-static (right), with the attempt number and plan. $ \Delta\text{Rank}$ shows the difference between SPECTRE and SPECTRE-static's ranking of each plan. SPECTRE-static's list of attempted plans is truncated here, but ends at attempt 11. SPECTRE-static's proposed plans between attempt $2 \text{--} 10$ all stage three objects from $\{0, 3, 4, 8\}$.}
\label{fig:adaptivity-example}
\end{figure*}

\subsection{Main Results}\label{sec:main-results}

We compare the planners on held-out problems at all difficulty levels. SPECTRE has the lowest mean failed-refinement count and runtime in each environment (Figure~\ref{fig:main-results}).

\textbf{SB2D.} SPECTRE, PIGINet, and LAZY require about two failed refinement attempts or fewer on average, and all three improve on Base. These results suggest that scene geometry helps identify which buttons require a tool. Refinement feedback may help SPECTRE and LAZY avoid repeated presses without the stick.

\textbf{DD2D.} Base averages 34.5 failed refinement attempts, its highest count across the three environments. Selecting a subset of blockers among distractors creates many candidate plans. PIGINet has $2.3\times$ SPECTRE's mean failed-refinement count and $1.9\times$ its mean runtime; the corresponding ratios for LAZY are $2.1\times$ and $2.7\times$. A likely explanation for SPECTRE's advantage is that refinement exposes which objects block the target's grasp, helping the ranker select candidates that stage those objects.

\textbf{Restock3D.} PIGINet has $10.4\times$ SPECTRE's mean failed-refinement count and $7.5\times$ its mean runtime; the corresponding ratios for LAZY are $3.2\times$ and $2.5\times$. We interpret this gap as a benefit of combining scene-based ranking with refinement feedback about placement clearance. For example, refinement can reveal that a grasp required by the object's initial position lacks shelf clearance.

\textbf{VLMPlan.} VLMPlan requires more refinement attempts and more planning time than SPECTRE in all three environments. Its inference time alone exceeds SPECTRE's total planning time in each environment.

\subsection{Generalization}\label{sec:generalization}

We test whether the learned methods can handle harder problems than those seen during training. We train each learned method on all difficulty levels (Full) or with the hardest level excluded ($-$Hard). Both versions are evaluated on the hardest level. Table~\ref{tab:generalization-fp} reports the paired per-problem change in failed refinement attempts ($-$Hard minus Full), with 95\% bootstrap CIs.

SPECTRE has the lowest mean failed-refinement count under both training conditions in every environment. Excluding the hardest level increases its mean count by 0.40 on SB2D, 6.68 on DD2D, and 0.40 on Restock3D. The CIs for these changes all include zero. PIGINet's and LAZY's increases on DD2D and Restock3D have CIs excluding zero.

\subsection{Ablation}\label{sec:ablation}

We compare three variants to isolate the contribution of refinement feedback (Table~\ref{tab:ablation-additive-fp}). \textbf{SPECTRE-static} uses only the static channel. \textbf{$+$Records} adds the evidence channel conditioned on failure records. \textbf{$+$Features} also adds the compiled features, yielding the full SPECTRE ranker.

Compared with static ranking, the full model reduces mean failed refinement attempts by approximately 57--60\% in all three environments. The record-only variant has lower means than static ranking, but the CIs for these differences include zero on SB2D and DD2D. On Restock3D, the interval excludes zero. Most of the observed improvement appears when the compiled features are added.

We show an example in Fig.~\ref{fig:adaptivity-example} comparing SPECTRE and SPECTRE-static on one DD2D problem. SPECTRE captures a failure record after attempt $1$, recording objects $\{1, 2, 3, 8\}$ as culprits named in a collision check when attempting to grasp object $10$. Soon after, at attempt 4, SPECTRE finds the correct plan staging $\{2, 3, 8\}$. SPECTRE-static does not condition on the failures or culprits, and instead repeatedly stages similar blocker combinations until attempt $11$.

\subsection{Real-World Validation}\label{sec:real-world}

We demonstrate SPECTRE in a real-to-sim-to-real restocking task (Figure~\ref{fig:teaser} and supplementary video). The robot is a TidyBot++ mobile manipulator~\cite{wu2024tidybot} with a seven-degree-of-freedom Kinova Gen3 arm and a Robotiq 2F-85 gripper. Following KinDER~\cite{huangKinDERPhysicalReasoning2026}, we initialize a Restock3D simulation from overhead-camera observations and robot proprioception. SPECTRE uses failure evidence during simulated refinement to re-rank the candidates, and the robot executes the resulting plan. Segment Anything Model 3 (SAM~3)~\cite{carion2025sam3segmentconcepts} detects and segments objects, providing feedback for visual servoing during grasping.

\section{Discussion}\label{sec:conclusion}
We introduced SPECTRE, a learned plan ranker that uses information computed during refinement to update candidate rankings. Ablations show that this evidence reduces failed refinement attempts relative to static ranking. SPECTRE reduces planning time relative to the baselines and generalizes to harder problems excluded from training.

\textbf{Limitations.} Collecting training data can be expensive because we refine every candidate in each pool. At test time, SPECTRE ranks a fixed pool and does not guide candidate generation. If the pool contains no refinable skeleton, the planner terminates without a solution when the pool or computation budget is exhausted. Future work could use refinement evidence to guide candidate generation and pool replenishment. In our fully observable setting, a static ranker could in principle predict plan feasibility from the initial scene and candidate plan. The benefit of refinement feedback may therefore decrease as these predictions improve. Under partial observability, feedback from perception or execution could also reveal previously unobserved physical constraints. Future work could extend SPECTRE to use these observations when ranking plans.

\section*{Acknowledgment}
We used Claude Code (Anthropic, Opus 4.8) for assistance in code implementation, debugging, and experiment scripting. All main scientific contributions---including conceptual design, mathematical formulations, data analysis,  manuscript text, and core software design---were developed by the authors, who have reviewed and assume full responsibility for any generated code.

\bibliographystyle{IEEEtran}
\bibliography{example}

\begin{appendices}
\begin{algorithm}[H]
\caption{SPECTRE planning loop}
\label{alg:spectre}
\footnotesize %
\begin{algorithmic}[1]
\REQUIRE problem $(x_0, g)$; ranker $z(x_0, g, \sigma,\mathcal{F})$; refiner
  $\mathrm{refine}(\sigma, x_0) \in \Omega(\sigma)\cup\mathcal{E}$; batch size $k$
\STATE $\mathcal{P} \leftarrow \textsc{TopKPlanner}(\mathrm{abs}(x_0), g)$
  \COMMENT{Skeleton enumerator}
\STATE $\mathcal{S} \leftarrow \emptyset;\; \mathcal{F} \leftarrow \emptyset$
  \COMMENT{Pool, failure history}
\LOOP
  \STATE $\mathcal{S}_k \leftarrow \textsc{Next}(\mathcal{P}, k)$
    \COMMENT{$\leq k$ new goal-reaching skeletons}
  \STATE \textbf{if} $\mathcal{S}_k = \emptyset$ \textbf{then return} $\bot$
    \COMMENT{Enumeration exhausted}
  \STATE $\mathcal{S} \leftarrow \mathcal{S} \cup \mathcal{S}_k$
  \WHILE[Untried candidates]{$\mathcal{S}_{\mathcal{F}} \neq \emptyset$}
    \STATE $\sigma \leftarrow \arg\max_{\sigma' \in \mathcal{S}_{\mathcal{F}}} z(x_0, g, \sigma', \mathcal{F})$
      \COMMENT{Re-rank under $\mathcal{F}$}
    \STATE $y \leftarrow \mathrm{refine}(\sigma, x_0)$
    \STATE \textbf{if} $y \in \Omega(\sigma)$ \textbf{then return} $(\sigma, y)$
      \COMMENT{Successful plan refined}
    \STATE $\mathcal{F} \leftarrow \mathcal{F} \cup \{(\sigma, y)\}$
      \COMMENT{$y \in \mathcal{E}$: Append the failure records}
  \ENDWHILE
\ENDLOOP
\end{algorithmic}
\end{algorithm}

\section{SPECTRE Planning Loop}
\label{app:algorithm}

Algorithm~\ref{alg:spectre} states the skeleton-selection procedure of Sec.~\ref{sec:overview} in a general, batched form. It follows the structure of PIGINet's \textsc{Batch-Sorted} algorithm~\cite{yangPIGINetSequenceBasedPlan2023}, but the main difference is that our ranker uses a failure history $\mathcal{F}$ that accumulates records during a planning episode, and needs to be updated upon each refinement failure. Our algorithm draws a pool of at most $k$ new goal-reaching skeletons from a top-$k$ planner~\cite{katzNovelIterativeApproach2018}, refines them in ranked order, appends failure records upon failure, and continues until a success is found or if the pool is exhausted. If the pool is exhausted, the algorithm can continue by drawing another batch and repeating the inner while loop. The failure history is still kept between batches.

In our experiments, we use a limited version of this algorithm, where we only draw one batch, with $k = K_{\max} \leq 200$ (Table~\ref{tab:data-collection}), so the outer loop only executes once. For SPECTRE-static (see Sec.~\ref{sec:ablation}), we use a further modification where the ranker always scores candidates under the empty history, so that $z(x_0, g, \sigma, \emptyset) = \mathrm{static}(x_0, g, \sigma)$ and the scores do not change between refinement attempts. The history $\mathcal{F}$ is still updated, but only to track which candidates remain untried. \textsc{Batch-Sorted} additionally applies a threshold filter that discards plans whose predicted feasibility is below $0.5$~\cite{yangPIGINetSequenceBasedPlan2023}. We do not perform this threshold filter, as we only used one pool per problem and our algorithm performed sufficiently without it. However, this is a natural extension that can be implemented and tuned for better performance if needed, especially if multiple pools are expected to be generated for a given problem.

\begin{table}[t]
\centering
\caption{DD2D shape families}
\label{tab:dd2d-shapes}
\renewcommand{\arraystretch}{1.08}
\begin{tabular}{@{}lll@{}}
\toprule
Family & Dimensions (cm) & Convex \\
\midrule
Can       & Circle, diameter $U[4, 8]$ & Yes \\
Bowl      & Circle, diameter $U[8, 12]$ & Yes \\
Box       & $U[5, 20] \times U[4, 12]$ & Yes \\
Pillcase  & Capsule, length $U[10, 18]$ $\times$ width $U[2, 4]$ & Yes \\
Dumbbell  & $U[10, 18] \times U[4, 7]$ & No \\
Shoe (L)  & $U[10, 16] \times U[7, 11]$ & No \\
Horseshoe & $U[7.8, 9.8] \times U[5.2, 7.2]$ & No \\
\bottomrule
\end{tabular}
\tablenote{$U[a, b]$ is the uniform distribution on $[a, b]$. For the non-convex families, the dimensions listed describe the shape's convex hull for simplicity.}
\end{table}
\begin{table}[t]
\centering
\caption{Data collection per stratum}
\label{tab:data-collection}
\setlength{\tabcolsep}{0pt}

\providecommand{\blockhead}[1]{\makebox[0pt][l]{#1}}
\renewcommand{\arraystretch}{1.08}
\begin{tabular*}{\columnwidth}{@{\extracolsep{\fill}}lrrrrrrr@{}}
\toprule
Stratum & $K_{\max}$ & Pool & Feasible & $r_{\mathrm{cap}}$ (s) & Train & Val & Test \\
\midrule
\multicolumn{8}{@{}l@{}}{\blockhead{\textit{StickButton2D} (5 samples per step; 4.1\% of test candidates feasible)}} \\
\quad $b_1$ & 200 &   2 &  1 & 20 & 100 & 25 & 25 \\
\quad $b_2$ & 200 &  15 &  2 & 20 & 100 & 25 & 25 \\
\quad $b_3$ & 200 & 200 &  4 & 20 & 100 & 25 & 25 \\
\quad $b_5$ & 200 & 200 &  8 & 20 & 100 & 25 & 25 \\
\midrule
\multicolumn{8}{@{}l@{}}{\blockhead{\textit{DD2D} (10 samples per step; 17.1\% of test candidates feasible)}} \\
\quad $s_0$ & 200 & 200 & 58 & 2 & 100 & 25 & 25 \\
\quad $s_1$ & 200 & 200 & 36 & 2 & 100 & 25 & 25 \\
\quad $s_2$ & 200 & 200 & 20 & 2 & 100 & 25 & 25 \\
\quad $s_3$ & 200 & 200 &  3 & 2 & 100 & 25 & 25 \\
\midrule
\multicolumn{8}{@{}l@{}}{\blockhead{\textit{Restock3D} (6 samples per step; 14.5\% of test candidates feasible)}} \\
\quad $n_6$ &  35 &  35 &  6 & 60 & 100 & 20 & 40 \\
\quad $n_7$ &  40 &  40 & 11 & 65 & 100 & 20 & 40 \\
\quad $n_8$ & 135 & 135 & 12 & 65 &  50 & 10 & 20 \\
\quad $n_9$ & 185 & 185 & 19 & 75 &  50 & 10 & 20 \\
\bottomrule
\end{tabular*}
\tablenote{$K_{\max}$ is the maximum number of abstract skeletons generated per problem and $r_{\mathrm{cap}}$ is the refinement budget per skeleton. Pool and Feasible describe the median number of skeletons in a problem's pool and the median number of skeletons that refine successfully, both derived from the test set. Train, Val, and Test are the numbers of problems in each split.}
\end{table}

\begin{figure*}[t]
\centering
\providecommand{\panelheight}{1.36in}
\providecommand{\panelgap}{0.01\textwidth}
\begin{minipage}[t]{0.275\textwidth}\centering
  \includegraphics[height=\panelheight]{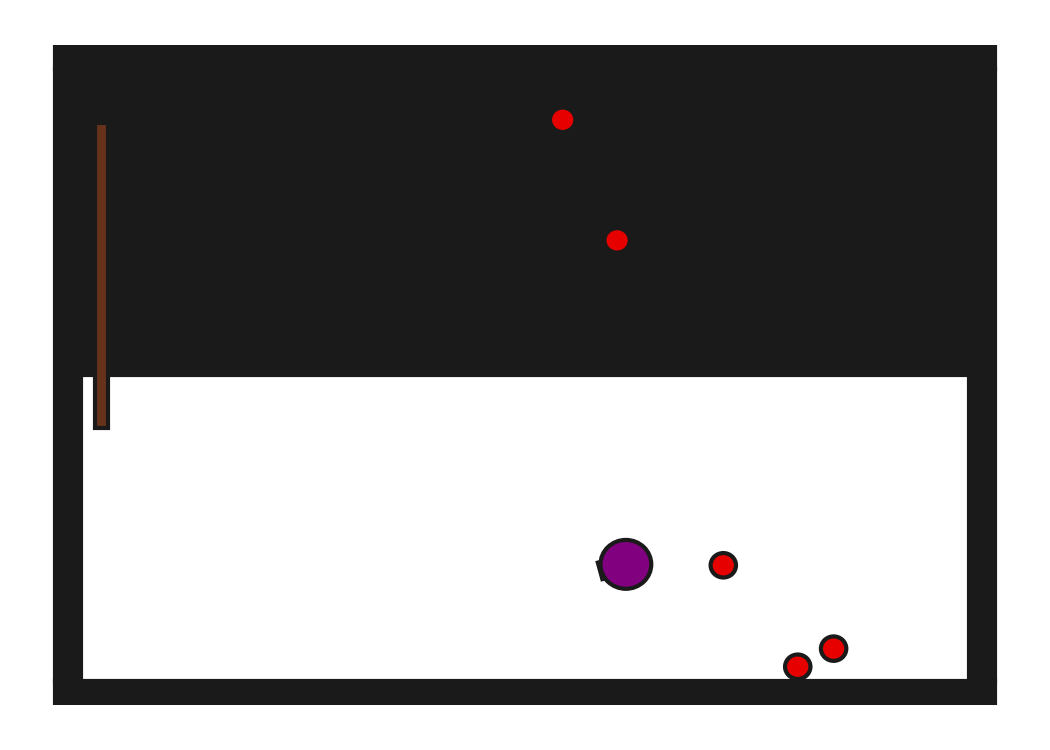}\\[2pt]
  {\footnotesize (a) StickButton2D}
\end{minipage}\hspace{\panelgap}%
\begin{minipage}[t]{0.46\textwidth}\centering
  \includegraphics[height=\panelheight]{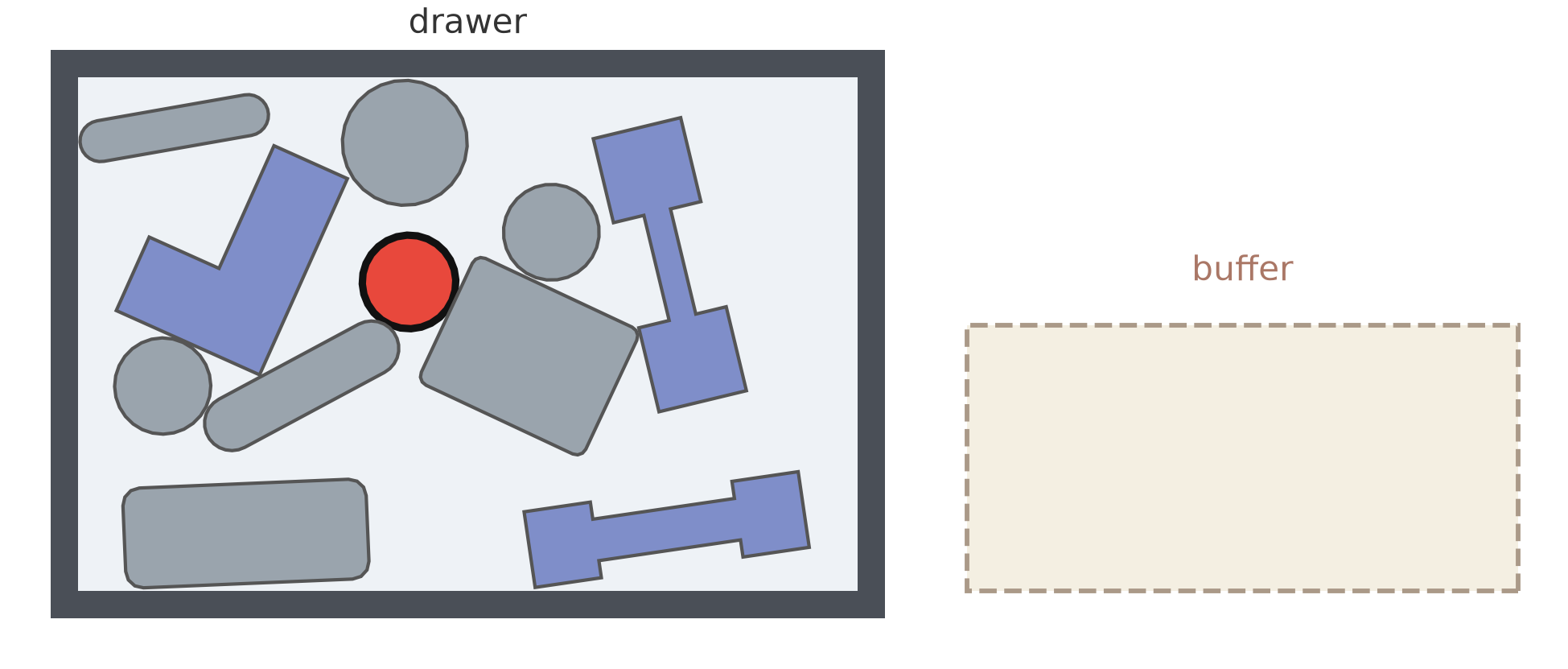}\\[2pt]
  {\footnotesize (b) DD2D}
\end{minipage}\hspace{\panelgap}%
\begin{minipage}[t]{0.245\textwidth}\centering
  \includegraphics[height=\panelheight]{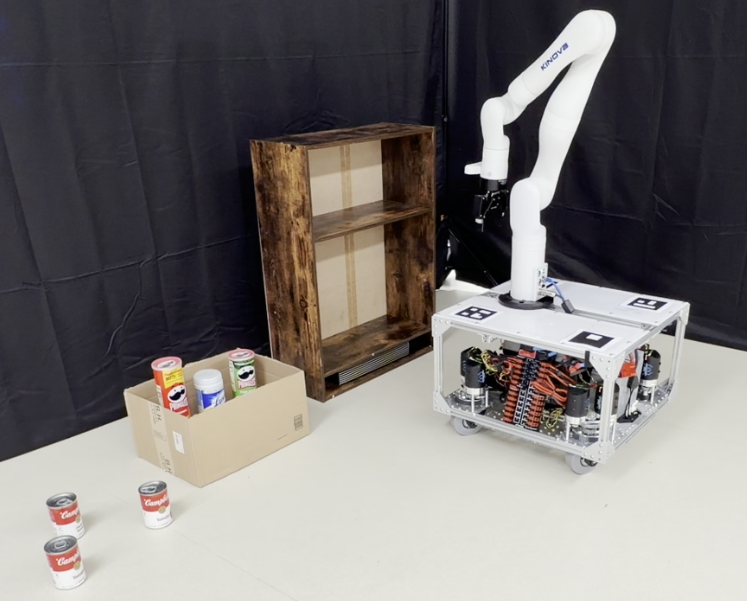}\\[2pt]
  {\footnotesize (c) Restock3D}
\end{minipage}
\caption{Initial scenes of the three evaluation environments. (a) StickButton2D: the purple robot must press all of the small red buttons by touching them. The black section represents the table where a stick is required to reach the buttons. (b) DD2D: the parallel grippers must pick the red target object and can clear clutter by placing it onto a buffer tray. (c) Restock3D: the mobile manipulator must place all of the objects (of varying dimensions) onto the shelf.}
\label{fig:environments}
\end{figure*}

\section{Environment Details}
\label{app:environments}

This appendix expands the environment summaries of Sec.~\ref{sec:envs}, including a description of the environment details, its difficulty strata, and the abstractions used. We include a reference photo of representative initial scene states in Fig~\ref{fig:environments}.

\subsection{StickButton2D (SB2D)}
\label{app:sb2d}

\textbf{Description.} StickButton2D comes directly from the KinDER benchmark~\cite{huangKinDERPhysicalReasoning2026} and is left unchanged. A holonomic disc robot must press every button in the environment. A table occupies the upper half of the workspace. The robot base cannot drive onto the table; only its arm and gripper can reach over it, so buttons on the table generally need to be pressed with the stick.

\textbf{Variants and strata.} Problems contain 1, 2, 3 or 5 buttons, which we write as strata $b_1$, $b_2$, $b_3$ and $b_5$. The 10-button variant $b_{10}$ was excluded; on a small sample of 20 problems, none were solvable within a budget of 200 maximum abstract skeletons, so additional re-ranking could not help.

\begin{symbolpar}
\textbf{Abstraction.} StickButton2D uses seven operators (\sym{RobotPressButtonFromNothing}, \sym{RobotPressButtonFromButton}, \sym{StickPressButtonFromNothing}, \sym{StickPressButtonFromButton}, \sym{PickStickFromNothing}, \sym{PickStickFromButton} and \sym{PlaceStick}) over the predicates \sym{Pressed}, \sym{Grasped}, \sym{HandEmpty}, \sym{RobotAboveButton}, \sym{StickAboveButton} and \sym{AboveNoButton}. The goal is \sym{Pressed} for every button.
\end{symbolpar}

This environment tests the relational decision of which buttons require tool usage, and has two main failure modes: pressing a button that needs the stick without holding it, and accidentally pressing a different button while moving through a crowded region.

\subsection{Drawer Decluttering 2D (DD2D)}
\label{app:dd2d}

\textbf{Description.} DD2D is a top-down 2D environment built on Shapely. A parallel-jaw gripper must retrieve a target item from a cluttered drawer, staging blockers onto a small buffer tray beside the drawer when they obstruct the target's grasp. The gripper is represented by two finger rectangles, each 2.5 cm wide and 2.0 cm thick. The drawer's width is drawn uniformly from $U[35, 50]$ cm and its depth from $U[28, 40]$ cm, with a 1.5 cm wall band. The buffer's length is drawn from $\lambda \cdot U[25, 45]$ cm and its depth from $\lambda \cdot U[12, 20]$ cm, with buffer scale $\lambda = 0.8$. This value was chosen via a sweep as the tightest setting inside the environment's designed operating range, where the hardest problem distribution ($3$ blockers) was still generable, and the pool's feasibility rate was sufficiently high.

\textbf{Objects.} The scene generator adds 9 to 12 clutter objects per scene in addition to the target. We use the seven shape families of Table~\ref{tab:dd2d-shapes}.

\textbf{Variants and strata.} The stratum is the size of the minimal set of blockers that must be staged before the target can be retrieved: 0, 1, 2 or 3, which we write as $s_0$, $s_1$, $s_2$ and $s_3$. Strata are assigned by rejection sampling. Each sampled scene is labelled using an exact geometry-informed labeller that enumerates clearing subsets and certifies the feasibility of each. The problem is kept if at least one clearing subset is labelled feasible and the minimal feasible subset size equals the requested stratum; this is checked again at refinement time to throw out false-positive or false-negative labels.

\begin{symbolpar}
\textbf{Abstraction.} DD2D uses three operators (\sym{pick(o)}, \sym{place-buffer(o)} and \sym{retrieve(o)}) over the predicates \sym{in-drawer}, \sym{on-buffer}, \sym{holding}, \sym{target}, \sym{extracted} and \sym{handempty}.
\end{symbolpar}

We built this problem as it demonstrates a case where operator-level feasibility statistics are less informative, because the decision is relational and requires picking which subset to stage, while ignoring many distracting objects. For instance, if blockers A, B, and C can and must be moved to open the grasp corridor, \sym{pick(A)}, \sym{pick(B)} and \sym{pick(C)} each succeed individually and in pairs, yet every plan that stages only one or two of them fails at \sym{retrieve}. Failure records naming culprits (Sec.~\ref{sec:records}) are especially useful here, as naming the blocking items is what helps to distinguish the right subset.

\begin{table*}[!t]
\centering
\caption{Wall-clock to first success per stratum}
\label{tab:wall-clock-strata}
\providecommand{\ci}[2]{[#1,\,#2]}
\providecommand{\best}[1]{\textbf{#1}}
\providecommand{\grpsep}{16pt}
\providecommand{\cisep}{4pt}
\renewcommand{\arraystretch}{1.08}
\begin{tabular}{@{}l@{\hspace{\grpsep}}r@{\hspace{\cisep}}l@{\hspace{\grpsep}}r@{\hspace{\cisep}}l@{\hspace{\grpsep}}r@{\hspace{\cisep}}l@{\hspace{\grpsep}}r@{\hspace{\cisep}}l@{\hspace{\grpsep}}r@{\hspace{\cisep}}l@{}}
\toprule
\textit{StickButton2D} & \multicolumn{2}{c}{$b_1$} & \multicolumn{2}{c}{$b_2$} & \multicolumn{2}{c}{$b_3$} & \multicolumn{2}{c}{$b_5$} & \multicolumn{2}{c}{All} \\
\cmidrule(lr){2-3} \cmidrule(lr){4-5} \cmidrule(lr){6-7} \cmidrule(lr){8-9} \cmidrule(l){10-11}
\quad Base    & \best{2.5} & \ci{2.4}{2.6} & 4.5 & \ci{1.9}{7.8} & 30.9 & \ci{18.2}{46.1} & 544.8 & \ci{376.7}{728.2} & 145.7 & \ci{87.4}{212.7} \\
\quad SPECTRE & \best{2.5} & \ci{2.4}{2.6} & 3.0 & \ci{1.5}{5.1} & \best{7.7} & \ci{2.8}{14.1} & \best{25.8} & \ci{14.3}{39.1} & \best{9.7} & \ci{6.1}{14.0} \\
\quad PIGI    & \best{2.5} & \ci{2.4}{2.6} & \best{1.6} & \ci{0.8}{2.6} & 10.1 & \ci{5.5}{15.3} & 57.9 & \ci{29.7}{90.3} & 18.0 & \ci{9.9}{28.0} \\
\quad LAZY    & \best{2.5} & \ci{2.4}{2.6} & 2.8 & \ci{1.0}{5.5} & 11.8 & \ci{4.6}{21.0} & 30.2 & \ci{16.3}{47.2} & 11.8 & \ci{7.3}{17.2} \\
\quad VLMPlan & 15.2 & \ci{13.8}{16.8} & 39.7 & \ci{21.3}{71.9} & 34.6 & \ci{27.3}{42.4} & 206.1 & \ci{37.5}{440.6} & 73.9 & \ci{28.5}{142.2} \\
\midrule
\textit{DD2D} & \multicolumn{2}{c}{$s_0$} & \multicolumn{2}{c}{$s_1$} & \multicolumn{2}{c}{$s_2$} & \multicolumn{2}{c}{$s_3$} & \multicolumn{2}{c}{All} \\
\cmidrule(lr){2-3} \cmidrule(lr){4-5} \cmidrule(lr){6-7} \cmidrule(lr){8-9} \cmidrule(l){10-11}
\quad Base    & \best{0.4} & \ci{0.4}{0.4} & \best{0.5} & \ci{0.5}{0.5} & \best{1.1} & \ci{0.9}{1.4} & 10.1 & \ci{8.3}{11.8} & 3.0 & \ci{2.2}{4.0} \\
\quad SPECTRE & 0.5 & \ci{0.5}{0.5} & 1.7 & \ci{1.1}{2.4} & 1.6 & \ci{0.9}{2.4} & \best{2.0} & \ci{1.6}{2.6} & \best{1.5} & \ci{1.2}{1.8} \\
\quad PIGI    & 0.7 & \ci{0.7}{0.7} & 1.4 & \ci{0.9}{2.2} & 3.6 & \ci{2.2}{5.3} & 5.5 & \ci{4.0}{7.0} & 2.8 & \ci{2.1}{3.5} \\
\quad LAZY    & 0.5 & \ci{0.5}{0.6} & 3.1 & \ci{1.9}{4.6} & 4.8 & \ci{2.6}{7.9} & 7.2 & \ci{5.3}{9.3} & 3.9 & \ci{3.0}{5.0} \\
\quad VLMPlan & 70.6 & \ci{23.8}{136.0} & 64.4 & \ci{18.7}{122.7} & 77.6 & \ci{28.8}{141.7} & 99.9 & \ci{57.7}{150.7} & 78.1 & \ci{53.5}{106.3} \\
\midrule
\textit{Restock3D} & \multicolumn{2}{c}{$n_6$} & \multicolumn{2}{c}{$n_7$} & \multicolumn{2}{c}{$n_8$} & \multicolumn{2}{c}{$n_9$} & \multicolumn{2}{c}{All} \\
\cmidrule(lr){2-3} \cmidrule(lr){4-5} \cmidrule(lr){6-7} \cmidrule(lr){8-9} \cmidrule(l){10-11}
\quad Base    & 362 & \ci{252}{486} & 230 & \ci{155}{318} & 2212 & \ci{1229}{3308} & 1717 & \ci{1004}{2580} & 852 & \ci{596}{1141} \\
\quad SPECTRE & \best{96} & \ci{81}{112} & \best{104} & \ci{89}{118} & \best{287} & \ci{177}{461} & \best{133} & \ci{107}{160} & \best{137} & \ci{113}{171} \\
\quad PIGI    & 231 & \ci{180}{286} & 308 & \ci{257}{359} & 1747 & \ci{1451}{2080} & 3345 & \ci{2822}{4103} & 1028 & \ci{799}{1285} \\
\quad LAZY    & 225 & \ci{173}{285} & 171 & \ci{132}{217} & 602 & \ci{377}{915} & 651 & \ci{465}{850} & 341 & \ci{276}{417} \\
\quad VLMPlan & 853 & \ci{357}{1830} & 3294 & \ci{1690}{5079} & 8901 & \ci{7013}{11012} & 9450 & \ci{7510}{11284} & 5624 & \ci{4253}{7016} \\
\bottomrule
\end{tabular}
\tablenote{Mean wall-clock to first success (s), with the $95\%$ bootstrap CI of the mean in brackets. Means and CIs are given for each stratum for all three environments. The All column pools every problem of the environment. Bold marks the lowest mean in each column, and ties at the reported precision are all bold.}
\end{table*}
\subsection{Restock3D}
\label{app:restock3d}

\textbf{Description.} This environment is a 3D restocking task in a kinematic PyBullet simulation, built as an extension of Shelf3D~\cite{huangKinDERPhysicalReasoning2026} by using objects of varied widths and heights and a shelf with two different clearances.

The robot must store every object onto a single shelf with two sections: a tall section (bottom, clearance 27 cm) and a short section (top, clearance 22 cm). The shelf board is 50 cm wide and 25.4 cm deep. The robot uses a reach-over, top-down grasp to handle cases such as objects starting in a box on the floor, where a side grasp may collide with the box. Objects can obstruct grasps as well, such as when reaching for an object that has another object in front of it.

Placing on a shelf level finds a lateral slot at a fixed placement depth in the shelf, rather than allowing for a varying placement depth. This was a practical choice made to retain a packing constraint while limiting how much refinement time would be needed per problem. Allowing the placement depth to vary is a natural extension that is simple to implement, but some preliminary tests suggested it would significantly increase refinement times, making it harder to gather a dataset.

\textbf{Objects.} Objects are blocks with sampled dimensions. Width is drawn from $U[2, 8]$ cm, depth is fixed at 5 cm, and height is in $[5, 17]$ cm. Heights are drawn from three bands per problem: several forced-tall objects in $U[12.1, 17]$ cm (which only fit the tall section), near-cutoff objects in $U[9, 15]$ cm (which are near the short-section limit), and free objects in $U[5, 12]$ cm. The fit cutoffs are 12 cm (short section) and 17 cm (tall section), each 10 cm below the section clearance; this is because the gripper needs about 10 cm above an object to insert it without colliding with the board above.

\textbf{Variants and strata.} Problems contain 6, 7, 8 or 9 objects, which we write as strata $n_6$, $n_7$, $n_8$ and $n_9$, with (forced-tall, near-cutoff, free) counts of $(1, 2, 3)$, $(1, 2, 4)$, $(2, 2, 4)$ and $(2, 3, 4)$.

\begin{symbolpar}
\textbf{Abstraction.} Three operators (\sym{pick(o)}, \sym{place\_tall(o)} and \sym{place\_short(o)}) over the predicates \sym{HandEmpty}, \sym{Holding}, \sym{OnFloor} and \sym{Stored}. The operators \sym{place\_tall} and \sym{place\_short} have identical symbolic effects, but are executed as placing on the tall-clearance and short-clearance section respectively. The goal is \sym{Stored} for every object.
\end{symbolpar}

We chose this environment since feasibility depends on a continuous packing budget and on object heights near a threshold. This demonstrates a case where it is useful for a planner to utilize information about which placements failed and why. Like the other environments, reasoning is also at a subset level, where the planner must decide which subset of objects should go on the top or bottom level. Lastly, we wanted to demonstrate SPECTRE on a 3D environment that we could execute on a real robot (Sec.~\ref{sec:real-world}).

\section{Data Collection}
\label{app:data}

\textbf{Protocol.} This appendix expands the data-collection summary of Sec.~\ref{sec:setup}. For each problem, we generate a candidate pool of up to $K_{\max}$ goal-reaching skeletons, then refine every skeleton in the pool with its own refinement budget $r_{\mathrm{cap}}$, recording the outcome (both boolean success or failure and the wall-clock time spent) and the failure records (Sec.~\ref{sec:records}). If a problem's pool contains no feasible skeleton, the problem and pool are discarded, and a new problem is drawn instead. This ensures that every stored episode has at least one feasible candidate. Table~\ref{tab:data-collection} lists the settings per stratum.

\textbf{Pool generation, $K_{\max}$ and $r_{\mathrm{cap}}$.} $K_{\max}$ is the cap on the number of skeletons enumerated per problem. On DD2D and Restock3D, every pool reaches the cap (100\% of episodes). On StickButton2D, this is only true for 3 and 5 buttons. $r_{\mathrm{cap}}$ is the wall-clock refinement budget for each skeleton.

\textbf{Stratification and splits.} StickButton2D and DD2D are balanced $1{:}1{:}1{:}1$ across strata, with 400 / 100 / 100 train / validation / test problems. Restock3D is $2{:}2{:}1{:}1$ for $n_6$ to $n_9$ respectively, with 300 / 60 / 120 train / validation / test problems. We use fewer problems for the two hardest strata, where pools are significantly larger than those of $n_6$, $n_7$ (by $\sim 3 \text{--} 5 \times)$ and where refinements are the most expensive. 

\section{Wall-Clock Time by Stratum}
\label{app:wall-clock}

Table~\ref{tab:wall-clock-strata} breaks down the wall-clock results of Fig.~\ref{fig:main-results} by difficulty stratum. Specifically, the table's All column gives the per-environment means shown in that figure. SPECTRE has the lowest mean in the hardest stratum of every environment and in every Restock3D stratum, as well as having the lowest mean in the ALL column for all environments.

\end{appendices}

\end{document}